\documentclass{article}

\usepackage[sglblindworkshop,final]{neurips_2026}

\workshoptitle{Second Workshop on ML×OR: Mathematical Foundations and Operational Integration of Machine Learning for Uncertainty-Aware Decision-Making}

\usepackage[utf8]{inputenc} 
\usepackage[T1]{fontenc}    
\usepackage{hyperref}       
\usepackage{url}            
\usepackage{booktabs}       
\usepackage{siunitx}        
\usepackage{etoolbox}       
\usepackage{amsfonts}       
\usepackage{amsmath}        
\usepackage{algorithm}      
\usepackage{algpseudocode}  
\usepackage{nicefrac}       
\usepackage{microtype}      
\usepackage{xcolor}         
\robustify\bfseries
\hypersetup{hidelinks,hypertexnames=false}

\title{Validation-Selected Post-Hoc Calibration of Joint Crash Risk in Multi-Asset Scenario Generators}

\author{%
  Yanhui Ren\thanks{These authors contributed equally.} \\
  Statistics and Operations Research\\
  University of North Carolina at Chapel Hill\\
  Chapel Hill, NC \\
  \texttt{yar@ad.unc.edu} \\
  \And
  Ximan Sun\footnotemark[1] \\
  Pratt School of Engineering\\
  Duke University \\
  Durham, NC \\
  \texttt{ximan.sun@duke.edu} \\
  \And
  Zhiyuan Julian Su \\
  Pratt School of Engineering\\
  Duke University \\
  Durham, NC \\
  \texttt{zhiyuan.j.su@duke.edu} \\
}

\begin{document}

\maketitle

\begin{abstract}
Multi-asset scenario generators can match marginal and correlation summaries
yet misrepresent joint downside events. We propose a validation-selected,
base-generator-agnostic corrective transport for finite scenario samples. In
training-reference probability-integral-transform (PIT)/logit coordinates, a
low-capacity rectified flow learns from tail-biased source--target pairs, while a
chronological internal suffix selects strength from candidates including the
identity. Across rolling out-of-sample (OOS) tests on two Fama--French industry
panels and one sector exchange-traded-fund (ETF) panel, a deliberately
misspecified stress proxy's reference-threshold lower-tail root-mean-square
error (RMSE) falls by 9.3\%--12.2\% and joint-crash gap by 17.4\%--17.6\%; all six
improvements remain pointwise supported across tested circular block lengths.
The selector leaves the proxy unchanged in 35.5\%--38.7\% of windows. A
self-ranked audit is consistent with a marginal/threshold contribution but does
not support broad rank-dependence improvement. No monthly mean--conditional
value-at-risk (CVaR) interval excludes zero. Three unadjusted daily Gaussian
intervals do, but one simply rescales turnover; these tests do not establish a
general decision gain. The results support selective repair of severe
reference-threshold misspecification, but not general dependence or decision
improvement.
\end{abstract}

\section{Introduction}

Scenario-based decisions inherit the joint distribution represented by their
input scenarios \citep{kaut2007evaluation}. In multi-asset risk, linear correlation alone does not
characterize dependence in joint extremes
\citep{embrechts2002correlation}. This matters for tail-sensitive portfolio
models because their objectives depend on a small part of the scenario support
\citep{fairbrother2018scenario}. A generator may therefore look adequate under
marginal or correlation summaries while misrepresenting joint downside events.

The issue is visible even for standard financial panels. Across 31 rolling
windows for the Fama--French 12-industry panel (FF12), mean realized joint-crash
frequency is 3.3\%, while mean generated
frequency ranges from 4.8\% to 7.3\% across the three uncalibrated base methods.
These averages do not imply overstatement in every window.
Instead they motivate our question: can joint downside risk be corrected after
scenario generation, without retraining the base model or forcing a correction
when internal validation finds no gain?

We study a base-generator-agnostic post-hoc layer. It maps training observations
and generated scenarios to a common training-reference
probability-integral-transform (PIT)/logit representation, learns a regularized
rectified-flow correction, and uses an internal chronological validation slice
to select correction strength, including zero. The selector is a model-selection
device, not a non-harm guarantee. We use rectified flow as a lightweight,
sample-based transport parameterization: it avoids density evaluation,
accommodates tail-biased source--target pairing, and permits validation to tune
a single fitted correction down to the identity. We evaluate scenario quality
before passing scenarios to a tail-sensitive optimization pipeline and test
portfolio effects separately rather than assuming that they follow.

\paragraph{Relation to prior work.}
Formal probabilistic and copula calibration concern statistical compatibility
between predictive distributions and outcomes
\citep{gneiting2007probabilistic,ziegel2014copula}; here ``calibration'' denotes
the narrower post-hoc adjustment of selected joint-tail diagnostics. Post-hoc
methods recalibrate regression distributions, localized multivariate PIT vectors,
or the latent radii of conditional invertible flows
\citep{song2019distribution,kock2026localized,dheur2025latent}; a recent
nonparametric alternative uses conditional kernel mean embeddings
\citep{jung2026nonparametric}. Kernel distribution matching can instead enter
training \citep{marx2023calibration}, while ensemble copula coupling reconstructs
dependence after marginal postprocessing \citep{schefzik2013ecc}. Tail-GAN and
COMET Flows train tail-focused generators end to end
\citep{cont2025tailgan,mcdonald2022comet}. Flow matching and rectified flow provide
sample-based transport machinery \citep{liu2023rectified,lipman2023flow}. Recent
Bi-stage Flow Refinement (BFR) learns deterministic post-hoc flow corrections
for pretrained generators
\citep{peng2026rethinking}; in finance, RefineBridge learns context-conditioned
stochastic bridge refinement of foundation-model forecasts
\citep{bolton2026refinebridge}. Other approaches calibrate pretrained generators
to distributional constraints or feature distributions by fine-tuning model
parameters \citep{smith2026calibrating,diamant2026calibrating}. Our setting is
finite-sample joint-downside repair using only observed and generated samples,
without generator parameters, likelihoods, or invertibility. We combine
training-reference coordinates and tail-aware coupling with chronological
strength selection, including the identity, and compare reference-threshold
with self-ranked diagnostics. We do not claim a generic refinement interface or
the density and latent-calibration guarantees available to invertible models.

\paragraph{Contributions.}
First, relative to generic post-hoc flow refinement and parameter-level
generative-model calibration, we develop a finite-sample specialization for
joint-downside repair by combining training-reference coordinates, tail-aware
source--target pairing, and chronological validation over correction strengths
including the identity.
Second, we evaluate it in rolling OOS tests across two Fama--French industry
resolutions and one sector-ETF panel with block-bootstrap sensitivity. Third, we
pair reference-threshold and self-ranked diagnostics with separate mean--CVaR
tests to examine whether improvements reflect marginal/threshold fidelity or
rank dependence; the two views are not an additive decomposition.

\section{Post-Hoc Calibration Layer}

\paragraph{Problem setting.}
Given an ordered outer-training sample $X^{\mathrm{tr}}$ and scenarios $Y$
from a fitted base generator, we seek a post-hoc map
$T_{\theta,\alpha}:\mathbb R^d\to\mathbb R^d$ that reduces prespecified
joint-downside discrepancies without replacing the generator. We
chronologically split $X^{\mathrm{tr}}$ into fitting and validation subsets and
randomly split $Y$ in the same proportion. The fitting subsets estimate the
field; the validation subsets select
$\alpha\in\mathcal A=\{0,0.25,0.5,0.75,1\}$. A retained positive strength is
then refitted on the complete outer-training observations and scenarios, whereas
$T_{\theta,0}(y):=y$ returns $Y$ exactly. Appendix~\ref{app:fit-select-refit}
gives the complete fit--select--refit protocol and split conventions.

\paragraph{Training-reference coordinates.}
For a real reference subset $A\subseteq X^{\mathrm{tr}}$ and asset $k$, define
\[
z_k^A(a)=\operatorname{logit}\!\left\{\widehat F_k^A(a)\right\},
\qquad
[\mathcal Q^A(z)]_k=Q_k^A\!\left\{\sigma(z_k)\right\},
\]
where $\widehat F_k^A$ is the empirical plotting-position map and $Q_k^A$ its
associated quantile map, both using finite-sample clipping. Internal
selection uses $A=X^{\mathrm{fit}}$; a retained positive strength refits with
$A=X^{\mathrm{tr}}$. These shared coordinates standardize scenarios relative
to training marginals, but the multivariate transport does not guarantee
preservation of the base sample's empirical marginals. Appendix~\ref{app:coordinates}
specifies the right-continuous CDF, clipping, and inverse-quantile conventions.

\paragraph{Tail-aware rectified flow.}
Unlike an end-to-end generative flow from noise to data, ours starts from an
already-generated scenario sample and parameterizes a corrective transport
toward the empirical training reference.
For $u\in[\epsilon,1-\epsilon]^d$, define the systemic score
\[
s(u)=\frac1d\sum_{k=1}^{d}u_k
-\frac qd\sum_{k=1}^{d}\left[\frac{q-u_k}{q}\right]_+.
\]
Here $[a]_+=\max(a,0)$.
Generated and observed samples are sorted by $s$, matched at shared
percentiles, and oversampled in the low-score tail. This avoids pairing a
central-ranked generated scenario with a tail-ranked observation and
concentrates supervision on pairs of similar within-sample downside rank.
Appendix~\ref{app:pairing} gives the exact sampling and order-statistic rules.
For $r=1,\ldots,N_{\mathrm{pair}}$, let $z_{s,r}$ be a generated source and
$z_{t,r}$ its observed target in logit space, draw
$\tau_r\sim\mathrm{Unif}(0,1)$ and set
$z_{\tau,r}=(1-\tau_r)z_{s,r}+\tau_r z_{t,r}$. The empirical flow-matching
data-fit term is
\[
\mathcal D_{\mathrm{FM}}(\theta)=\sum_{r=1}^{N_{\mathrm{pair}}}
\left\|v_\theta(z_{\tau,r},\tau_r)-(z_{t,r}-z_{s,r})\right\|_2^2.
\]
Here $v_\theta:\mathbb R^d\times[0,1]\to\mathbb R^d$; the reported
$\widehat\theta$ minimizes this term plus a ridge penalty. Conceptually, the
correction strength scales the fitted field:
\[
\frac{d z_\tau}{d\tau}
=\alpha\,v_{\theta}(z_\tau,\tau),
\qquad z_0=z^A(y).
\]
The reported map uses the clipped $K=8$ Euler endpoint $z^{(K)}$:
$T^A_{\theta,\alpha}(y)=\mathcal Q^A(z^{(K)})$ for $\alpha>0$, while
$T_{\theta,0}(y)=y$ is a separate exact identity branch. The formulation does
not prescribe a field architecture; all experiments use the low-capacity
linear-in-features ridge field in Appendix~\ref{app:vector-field}.

\paragraph{Internal validation selector.}
When the base sample already matches the prespecified validation diagnostics,
correction may be unnecessary; we therefore include the identity map as a
candidate.
The field fits only on $X^{\mathrm{fit}}$ and $Y^{\mathrm{fit}}$; every strength
then transports the same $Y^{\mathrm{val}}$ and is scored against
$X^{\mathrm{val}}$ using validation-reference thresholds. The score combines
pairwise lower-tail RMSE, the gap in the probability that at least
$\lceil\rho d\rceil$ assets fall below the $q$ threshold, and a lower-tail
CoVaR-style conditional-quantile RMSE \citep{adrian2016covar}. Their complete
finite-sample definitions are in Appendices~\ref{app:reference-diagnostics}
and~\ref{app:metric-errors}.
The selected strength is
\[
\widehat\alpha=\min\operatorname*{arg\,min}_{\alpha\in\mathcal A}
\left\{\mathcal L_{\mathrm{tail}}(\alpha)
+\mathcal L_{\mathrm{joint}}(\alpha)
+\mathcal L_{\mathrm{CoVaR}}(\alpha)\right\},
\]
where $\alpha=0$ is the identity and ties favor the weaker correction.
Thus the selector uses the same validation-reference threshold construction as
the primary OOS diagnostics. Self-ranking the generated sample is used only for
the OOS mechanism audit, not for selecting $\alpha$.
Because the three errors are added in raw units, the selector is unit-dependent;
normalized scoring is reported only as a sensitivity analysis. A positive
selection is refitted on the complete outer training window. Because the base
generator used that window, the suffix is not independent of base fitting, and
the selector does not guarantee non-harm on future windows.
Appendix~\ref{app:selector} gives the full selector and refit details.

\section{Rolling Out-of-Sample Evaluation}

\paragraph{Data and design.}
We use daily simple returns, stored in decimal units, for FF12 and the
Fama--French 30-industry panel (FF30) from 1990 through January 2026
\citep{frenchdatalibrary}, and the nine original Select Sector SPDR ETFs
(SectorETF) from 1999 through January 2026 \citep{statestreetsectoretf}.
Each experiment fits on 1,260
trading days, evaluates on the next 252, and advances by 252 days, yielding
31, 31, and 22 test windows. Each FF12/SectorETF window uses 1,500 scenarios
and FF30 uses 1,000. We calibrate Gaussian-copula, fixed-$t_5$-copula, and
stress-proxy scenarios. The proxy augments a Gaussian copula with systemic
co-crashes; it is a controlled stress test, not a published competing generator.
The main rolling experiment is unconditional
and does not use regime labels.

\paragraph{Complementary mechanism audit.}
At $q=0.05$ and $\rho=0.5$, reference-threshold diagnostics retain
marginal/threshold and dependence discrepancies, whereas the self-ranked audit
ranks each sample by its own marginals to emphasize rank dependence. Their
contrast is an audit, not an additive decomposition; definitions are in
Appendices~\ref{app:reference-diagnostics}--\ref{app:metric-errors}. Differences
are paired by window, $\Delta=\text{calibrated}-\text{base}$; negative is better.

We report 95\% pointwise circular block-bootstrap intervals
\citep{politis1992circular} with $\ell=5$; Appendix~\ref{app:inference} gives
resampling, block sensitivity, and the exploratory Benjamini--Hochberg check
\citep{benjamini1995fdr}.

\begin{table}[htbp]
\centering
\scriptsize
\setlength{\tabcolsep}{2.2pt}
\caption{Rolling OOS reference-threshold deltas
($\Delta=\mathrm{calibrated}-\mathrm{base}$) with 95\% \emph{pointwise}
circular block-bootstrap intervals ($\ell=5$). FF12, FF30, and SectorETF have
31, 31, and 22 windows; $q=0.05$ and $\rho=0.5$. Negative is better; bold metric
blocks exclude zero.}
\label{tab:oos-main}
\begin{tabular*}{\linewidth}{@{\extracolsep{\fill}}ll
S[table-format=+1.5,table-model-setup=\bfseries]
S[table-format=+1.5,table-model-setup=\bfseries]
S[table-format=+1.5,table-model-setup=\bfseries]
S[table-format=+1.5,table-model-setup=\bfseries]
S[table-format=+1.5,table-model-setup=\bfseries]
S[table-format=+1.5,table-model-setup=\bfseries]@{}}
\toprule
& & \multicolumn{3}{c}{$\Delta$ lower-tail RMSE} & \multicolumn{3}{c}{$\Delta$ joint-crash gap} \\
\cmidrule(lr){3-5}\cmidrule(l){6-8}
Panel & Base & {$\Delta$} & {2.5\%} & {97.5\%} & {$\Delta$} & {2.5\%} & {97.5\%} \\
\midrule
FF12 & Gaussian & -0.00088 & -0.00857 & +0.00816 & \bfseries -0.00062 & \bfseries -0.00123 & \bfseries -0.00009 \\
FF12 & Student-$t$ & +0.00280 & -0.00561 & +0.01431 & -0.00002 & -0.00056 & +0.00049 \\
FF12 & Stress proxy & \bfseries -0.06371 & \bfseries -0.11671 & \bfseries -0.02139 & \bfseries -0.00961 & \bfseries -0.01720 & \bfseries -0.00329 \\
\addlinespace[2pt]
FF30 & Gaussian & +0.00659 & -0.00744 & +0.01883 & -0.00039 & -0.00145 & +0.00048 \\
FF30 & Student-$t$ & +0.00259 & -0.00561 & +0.01282 & -0.00005 & -0.00099 & +0.00098 \\
FF30 & Stress proxy & \bfseries -0.07308 & \bfseries -0.14331 & \bfseries -0.01794 & \bfseries -0.00727 & \bfseries -0.01466 & \bfseries -0.00113 \\
\addlinespace[2pt]
SectorETF & Gaussian & +0.00975 & -0.00044 & +0.02708 & +0.00060 & +0.00000 & +0.00137 \\
SectorETF & Student-$t$ & -0.00010 & -0.00030 & +0.00000 & +0.00000 & +0.00000 & +0.00000 \\
SectorETF & Stress proxy & \bfseries -0.07614 & \bfseries -0.11288 & \bfseries -0.03992 & \bfseries -0.01003 & \bfseries -0.01597 & \bfseries -0.00427 \\
\bottomrule
\end{tabular*}
\end{table}

\section{Results and Decision Study}

\paragraph{Reference-threshold gains and mechanism audit.}
Table~\ref{tab:oos-main} shows that the across-window mean of both conventional
proxy diagnostics decreases in each panel. Relative to the base errors,
lower-tail RMSE falls by
9.3--12.2\% and joint-crash gap by 17.4--17.6\%; all six intervals remain below
zero across tested block lengths. Self-ranked lower-tail RMSE is unresolved on
FF12 and FF30 and worsens on SectorETF; joint-crash gap improves only on FF12.
This pattern is consistent with a marginal/threshold contribution rather than
broad rank-dependence improvement. Signed frequencies are in
Appendix~\ref{app:signed-crash}.

\paragraph{Classical copulas are small and mixed.}
All classical lower-tail intervals in Table~\ref{tab:oos-main} span zero; only
the small FF12 Gaussian joint-crash change is supported. At $\ell=5$, 9 of the
36 primary cells improve and 2 worsen; complete cells, block-length counts, and
the multiplicity check are in Appendices~\ref{app:full-oos-results}
and~\ref{app:block-sensitivity}. FF30 proxy CoVaR rises by $0.00193$,
$[0.00074,\,0.00322]$, and the selector retains the proxy unchanged in
35.5--38.7\% of windows, so the results do not support a non-harm claim.

\paragraph{Exploratory mean--CVaR study.}
We ask whether these scenario changes affect unconditional FF12 mean--CVaR
portfolios with turnover costs \citep{rockafellar2000cvar}; protocols are in
Appendix~\ref{app:portfolio-study}. All 18 monthly intervals span zero. Daily,
3 of 18 are favorable, all Gaussian, with cost mechanically rescaling turnover;
these tests do not establish a general decision gain.

This is not a clean causal decision test. Limitations include the constructed
proxy, roughly 13 marginal tail observations per 252-day test window, one
scenario and flow seed per window, no independent post-selection gate test, and
inability to anticipate an unobserved future shift. Full-sample Cboe Volatility
Index labels are used only for post-hoc stratification, not allocation.

\section{Conclusion}

For the constructed stress proxy, validation-selected post-hoc transport
partially reduces severe reference-threshold joint-crash misspecification. The
self-ranked audit does not show broad rank-dependence improvement, and the
classical-copula and decision results do not support claims of general
improvement or non-harm.

\clearpage
{\small
\bibliographystyle{plainnat}
\bibliography{references}
}

\clearpage
\appendix
\counterwithin{table}{section}
\counterwithin{algorithm}{section}
\section{Complete Calibration Algorithm}
\label{app:calibration-algorithm}

\subsection{Rolling Fit--Select--Refit Protocol}
\label{app:fit-select-refit}

Algorithm~\ref{alg:tailcalib} gives the nested protocol used independently in
every outer rolling window. The base generator first fits on the complete outer
training window and emits a finite scenario sample. TailCalib then uses an
internal split solely to choose the correction strength.

\begin{algorithm}[htbp]
\caption{Rolling TailCalib fit--select--refit protocol}
\label{alg:tailcalib}
\begin{algorithmic}[1]
\Require Outer-training observations $X^{\mathrm{tr}}$; scenario sample $Y$
from a base generator fitted on $X^{\mathrm{tr}}$; strength grid
$\mathcal A=\{0,0.25,0.5,0.75,1\}$.
\Ensure Selected strength $\widehat\alpha$ and calibrated sample $\widetilde Y$.
\State Chronologically split
$X^{\mathrm{tr}}=(X^{\mathrm{fit}},X^{\mathrm{val}})$, with the final 25\%
forming $X^{\mathrm{val}}$.
\State Randomly permute scenario indices and split
$Y=(Y^{\mathrm{fit}},Y^{\mathrm{val}})$ using the same validation fraction.
\State Estimate assetwise reference transforms from $X^{\mathrm{fit}}$ and map
$X^{\mathrm{fit}}$ and $Y^{\mathrm{fit}}$ to common PIT/logit coordinates.
\State Construct tail-aware source--target pairs and fit one field
$v_{\widehat\theta^{\mathrm{fit}}}$.
\For{$\alpha\in\mathcal A$}
  \State Set $\widetilde Y^{\mathrm{val}}_0=Y^{\mathrm{val}}$ if $\alpha=0$;
  otherwise transport the same $Y^{\mathrm{val}}$ with
  $v_{\widehat\theta^{\mathrm{fit}}}$ at strength $\alpha$.
  \State Evaluate $\mathcal L_{\mathrm{val}}(\alpha):=
  \mathcal L_{\mathrm{tail}}(\alpha)+\mathcal L_{\mathrm{joint}}(\alpha)+
  \mathcal L_{\mathrm{CoVaR}}(\alpha)$ against $X^{\mathrm{val}}$.
\EndFor
\State Select
$\widehat\alpha=\min\operatorname*{arg\,min}_{\alpha\in\mathcal A}
\mathcal L_{\mathrm{val}}(\alpha)$, breaking ties toward the smallest $\alpha$.
\If{$\widehat\alpha=0$}
  \State \Return $\widetilde Y=Y$.
\Else
  \State Re-estimate the reference transforms and refit
  $v_{\widehat\theta^{\mathrm{tr}}}$ using all $X^{\mathrm{tr}}$ and $Y$.
  \State Apply $v_{\widehat\theta^{\mathrm{tr}}}$ to $Y$ using the previously selected
  $\widehat\alpha$; \Return $\widetilde Y$.
\EndIf
\end{algorithmic}
\end{algorithm}

The base generator is fitted on the full outer training window before TailCalib
is applied. Consequently, $X^{\mathrm{val}}$ is held out for calibration-strength
selection, but is not independent of base-generator fitting. Neither selection
nor refitting uses the subsequent outer test window $X^{\mathrm{te}}$. If the
identity is selected, the implementation returns $Y$ directly and does not
perform an unnecessary full-window field refit.
Validation counts use Python's nearest-even \texttt{round} applied to 25\% of
each sample. Selection is attempted only when every fitting and validation
subset meets the configured minimum size (eight observations in the primary
scenario-quality and monthly-portfolio runs, and 60 in the daily-portfolio
run). Otherwise the implementation bypasses selection and uses the configured
default $\alpha=1$; no reported run triggers this fallback.

\subsection{Training-Reference Transform and Quantile Convention}
\label{app:coordinates}

Let $A$ denote the transport-coordinate reference sample used at a particular stage:
$A=X^{\mathrm{fit}}$ during strength selection and $A=X^{\mathrm{tr}}$ during
positive-strength refitting. For asset $k$,
\[
\widehat F_k^A(t)=\frac{1}{|A|+1}\sum_{x\in A}\mathbb I\{x_k\le t\},\qquad
z_k^A(x)=\operatorname{clip}_{[-c,c]}\!\left[
\operatorname{logit}\!\left(
\operatorname{clip}_{[\epsilon,1-\epsilon]}\widehat F_k^A(x_k)
\right)\right],
\]
where $\epsilon=10^{-6}$, $c=7$, and $\sigma(t)=(1+e^{-t})^{-1}$. The forward
plotting-position map is based on the empirical cumulative distribution
function (CDF) and uses the right-continuous count
$\#\{x_k\le t\}/(|A|+1)$. After transport, we apply the sigmoid and map
each coordinate back with the linearly interpolated empirical quantile function
$Q_k^A$ of the same reference sample. Thus the return map is a
training-reference quantile map, not an exact inverse of the stepwise forward
plotting-position map. Because the learned map is multivariate, it need not preserve the
generated sample's empirical marginals.

\subsection{Tail-Aware Source--Target Pairing}
\label{app:pairing}

At either field-fitting stage, let $A$ be the real target sample and
$Y^{\mathrm{src}}$ the generated source sample, with $n_A=|A|$ and
$m_{\mathrm{src}}=|Y^{\mathrm{src}}|$. We construct
$N_{\mathrm{pair}}=\max\{n_A,m_{\mathrm{src}},1024\}$ pairs. Source and target samples are separately
sorted by the systemic score $s(u)$ defined in the main text. For pair $r$,
draw $H_r\sim\operatorname{Bernoulli}(0.5)$ and
$\xi_r\sim\operatorname{Unif}(0,1)$ independently across pairs and from one
another, and set
\[
p_r=\begin{cases}\xi_r^2,&H_r=1,\\\xi_r,&H_r=0.\end{cases}
\]
If $o_s$ and $o_t$ denote the source and target sorting permutations, the
paired order statistics, using zero-based indices, are
\[
o_s\!\left(\min\{\lfloor p_rm_{\mathrm{src}}\rfloor,m_{\mathrm{src}}-1\}\right),\qquad
o_t\!\left(\min\{\lfloor p_rn_A\rfloor,n_A-1\}\right).
\]
The same percentile is therefore used on both sides even when $n_A\ne m_{\mathrm{src}}$;
the implementation selects order statistics and does not interpolate indices.
The squared-uniform half of the draws concentrates mass near the lowest score.

\subsection{Vector-Field Parameterization and Numerical Integration}
\label{app:vector-field}

All reported experiments instantiate the field as
$v_W(z,\tau)=\phi(z,\tau)W$. Writing $u=\sigma(z)$ and
$d_\phi=4+3d$, we use
\[
\begin{aligned}
a(z)&=d^{-1}\sum_{k=1}^{d}\left[(q-u_k)/q\right]_+,
&b(z)&=d^{-1}\sum_{k=1}^{d}\mathbb I\{u_k<q\},\\
\phi(z,\tau)&=[\,1,\tau,a(z),b(z),z^\top,a(z)z^\top,b(z)z^\top\,].
\end{aligned}
\]
Thus $\phi\in\mathbb R^{1\times d_\phi}$ and $W\in\mathbb R^{d_\phi\times d}$.
For $r=1,\ldots,N_{\mathrm{pair}}$, let
$\Phi_{r\cdot}=\phi(z_{\tau,r},\tau_r)$ and
$\Gamma_{r\cdot}=(z_{t,r}-z_{s,r})^\top$, so
$\Phi\in\mathbb R^{N_{\mathrm{pair}}\times d_\phi}$ and
$\Gamma\in\mathbb R^{N_{\mathrm{pair}}\times d}$. The ridge estimate is
\[
\widehat W^{A}=\arg\min_W
\left\{\|\Phi W-\Gamma\|_F^2+\eta\|PW\|_F^2\right\},\qquad
P=\operatorname{diag}(0,1,\ldots,1)\in\mathbb R^{d_\phi\times d_\phi},
\]
with $\eta=0.001$; only the intercept is unpenalized. Here
$\widehat W^{X^{\mathrm{fit}}}$ instantiates
$\widehat\theta^{\mathrm{fit}}$, while
$\widehat W^{X^{\mathrm{tr}}}$ instantiates
$\widehat\theta^{\mathrm{tr}}$. For $\alpha>0$, set
$z^{(0)}=z^A(y)$ and use eight Euler steps to integrate the fitted field:
\[
z^{(j_{\mathrm E}+1)}=\operatorname{clip}_{[-c,c]}\!\left\{
z^{(j_{\mathrm E})}+\frac{\alpha}{K}v_{\widehat W^{A}}\!\left(
z^{(j_{\mathrm E})},j_{\mathrm E}/K\right)
\right\},\qquad j_{\mathrm E}=0,\ldots,K-1,\quad K=8.
\]
For $\alpha=0$, the implementation instead returns $Y$ directly.

\subsection{Validation Selector and Full-Window Refit}
\label{app:selector}

For each positive $\alpha$, the same field and the same generated validation
sample are used. The paper configuration scores
\[
\mathcal L_{\mathrm{val}}(\alpha)=
\mathcal L_{\mathrm{tail}}(\alpha)+
\mathcal L_{\mathrm{joint}}(\alpha)+
\mathcal L_{\mathrm{CoVaR}}(\alpha),
\]
using raw-unit errors with unit weights. The tail and joint terms are
dimensionless, whereas CoVaR is measured in decimal-return units; this raw sum
is therefore an operational, unit-dependent criterion. Strengths are examined in ascending
order and the incumbent is replaced only by a strictly smaller score; hence
identity and weaker-strength ties are retained. For validation diagnostics,
the real suffix is self-ranked, whereas each candidate sample is mapped through
the validation suffix's empirical plotting-position map. The fitting-reference transform is used
only to train and apply the transport. The paper configuration has no hard
guardrails, soft penalties, or CoVaR shrinkage. The normalized-selector
sensitivity instead uses, for
$\mathcal G=\{\mathrm{tail},\mathrm{joint},\mathrm{CoVaR}\}$,
$\sum_{g\in\mathcal G}\mathcal L_g(\alpha)/\{\mathcal L_g(0)+10^{-8}\}$.
Only after a positive strength is selected are the transforms and field refit
on the complete outer-training observations and generated sample.

\section{Evaluation Metrics and Statistical Inference}
\label{app:evaluation}

\subsection{Reference-Threshold Diagnostics}
\label{app:reference-diagnostics}

For any evaluation sample $U=(u_r)_{r=1}^{N_U}$, the empirical lower-tail coefficient and
joint-crash probability are
\[
\widehat\lambda^L_{ij}(U;q)=\frac{1}{N_Uq}\sum_{r=1}^{N_U}
\mathbb I\{u_{ri}<q,u_{rj}<q\},\quad i\ne j,\qquad
\widehat\lambda^L_{ii}(U;q)=1,
\]
\[
\widehat J_q(U)=\frac1{N_U}\sum_{r=1}^{N_U}\mathbb I\!\left\{
\sum_{k=1}^{d}\mathbb I\{u_{rk}<q\}\ge\lceil\rho d\rceil\right\}.
\]
Throughout, $q=0.05$, $\rho=0.5$, and tail events use the strict comparison
$u<q$. Lower-tail RMSE is the off-diagonal RMSE between real and generated
$\widehat\Lambda^L(U;q)=[\widehat\lambda^L_{ij}(U;q)]_{i,j=1}^d$ matrices,
with matrix diagonals set to one. For any two
$d\times d$ matrices $\mathsf E^{(1)}$ and $\mathsf E^{(2)}$, the off-diagonal
RMSE is
$\{[d(d-1)]^{-1}\sum_{i\ne j}(\mathsf E^{(1)}_{ij}-\mathsf E^{(2)}_{ij})^2\}^{1/2}$.
Joint-crash gap is
$|\widehat J_q(U^{\mathrm{real}})-\widehat J_q(U^{\mathrm{gen}})|$.

In the primary reference-threshold evaluation, the $N_{\mathrm{real}}$ real
observations receive within-window average ranks divided by
$N_{\mathrm{real}}+1$, while generated scenarios are mapped through the real
evaluation window's right-continuous empirical plotting-position map.
The diagnostic therefore asks whether scenarios cross the thresholds realized
in the subsequent market window; it retains both marginal/threshold and
dependence discrepancies.

\subsection{Self-Ranked Dependence Audit}
\label{app:self-ranked}

For each real, base, or calibrated sample
$\mathcal S=(x_r^{\mathcal S})_{r=1}^{N_{\mathcal S}}$, the self-ranked audit
uses average within-column ranks
$u_{rk}^{\mathrm{self}}=
\operatorname{rank}_{\mathcal S,k}(x_{rk}^{\mathcal S})/(N_{\mathcal S}+1)$
before recomputing $\widehat\Lambda^L(U^{\mathrm{self}};q)$ and
$\widehat J_q(U^{\mathrm{self}})$. This removes the shared
reference-threshold marginal channel and emphasizes rank dependence. It is a
complementary audit, not an algebraic decomposition of the primary metric.

\subsection{CoVaR, Value at Risk, Expected Shortfall, and Correlation Errors}
\label{app:metric-errors}

Following CoVaR's conditional-tail-risk motivation \citep{adrian2016covar}, we
use a lower-tail CoVaR-style diagnostic rather than the original system-level
$\Delta$CoVaR. For aligned returns $R=(r_{hk})\in\mathbb R^{N_U\times d}$ and
pseudo-observations $U$, let $I_i^q(U)$ index the
$h_q(N_U)=\max\{1,\lceil qN_U\rceil\}$ smallest entries in column $i$, breaking
cutoff ties by original row order. The implemented estimator is
\[
\widehat C_{ij}(R,U;q)=\operatorname{Quantile}_q
\{r_{hj}:h\in I_i^q(U)\}.
\]
The finite-sample quantile uses linear interpolation, matching the implementation.
CoVaR RMSE compares the off-diagonal entries of the corresponding real and
generated matrices. Marginal lower-return value-at-risk (VaR) and expected
shortfall (ES) estimators are
\[
\widehat{\operatorname{VaR}}^{-}_j(q)
=\operatorname{Quantile}^{\mathrm{lin}}_q\{r_{hj}:1\le h\le N_U\},\qquad
\widehat{\operatorname{ES}}^{-}_j(q)
=\frac{\sum_{h=1}^{N_U}r_{hj}\mathbb I\{r_{hj}\le
\widehat{\operatorname{VaR}}^{-}_j(q)\}}
{\sum_{h=1}^{N_U}\mathbb I\{r_{hj}\le
\widehat{\operatorname{VaR}}^{-}_j(q)\}}.
\]
Gaps are mean absolute errors across assets. The tables retain the conventional
label ``CVaR gap'' for this $\widehat{\operatorname{ES}}^{-}$ error. It is
distinct in orientation from the upper-tail loss CVaR used by the portfolio
objective, where $\operatorname{CVaR}^{\mathrm{loss}}_{0.95}(-R)$ corresponds
to the lower $q=0.05$ return tail. Correlation RMSE is
the off-diagonal RMSE between Pearson correlation matrices. Marginal-shift
audits additionally average the assetwise two-sample Kolmogorov--Smirnov (KS)
distance and one-dimensional Wasserstein distance.

\subsection{Circular Block Bootstrap and Multiplicity Check}
\label{app:inference}

For scenario-quality metrics, all paired differences are first formed by
outer test window. We resample circular blocks of window indices, compute the
mean paired difference for each resample, and use percentile 95\% intervals.
The main supplement tables use $B_{\mathrm{boot}}=5{,}000$ and block length
$\ell=5$; robustness uses $\ell\in\{1,3,5,8\}$. These are dependence-aware
pointwise intervals, not simultaneous guarantees. Nominal coverage is
interpreted under approximate stationarity and weak dependence of the
window-level differences at the chosen block scale; otherwise the intervals
are descriptive uncertainty summaries. The exploratory BH-10\% check applies Benjamini--Hochberg to
two-sided, null-centered circular-block-bootstrap $p$-values over the 36 primary
cells. It is a multiplicity diagnostic rather than a claim of confirmatory
false discovery rate (FDR) control under established dependence conditions.

\section{Data and Scenario Generators}

\subsection{Datasets and Rolling Windows}

FF12 and FF30 are daily value-weighted Fama--French industry simple returns,
stored in decimal units, from January 1990 through January 2026
\citep{frenchdatalibrary}. SectorETF contains the nine original Select Sector
SPDR ETF simple returns, also in decimal units, from January 1999 through
January 2026 \citep{statestreetsectoretf}. Thus $d=12$, $30$, and
$9$, respectively. Each outer window uses
1,260 training days, the next 252 days for evaluation, and a 252-day step,
yielding 31 FF12, 31 FF30, and 22 SectorETF test windows. FF12 and SectorETF use
1,500 generated scenarios per window; FF30 uses 1,000. The primary calibration
and evaluation are unconditional and do not use regime labels.

\subsection{Gaussian and Student-\texorpdfstring{$t$}{t} Copulas}

Gaussian-copula scenarios use rank-Gaussian training scores, their empirical
correlation matrix with $10^{-6}$ diagonal jitter, and assetwise empirical
training quantiles. The Student-$t$ base uses the same jittered score
correlation and a fixed five degrees of freedom \citep{demarta2005tcopula}.
Simulated $t$ scores are
average-ranked within each generated dimension before applying the same
empirical marginal quantiles. These are fitted base generators, not oracle test
distributions.

\subsection{Constructed Injected-Crash Proxy}

The stress proxy is deliberately constructed and is not presented as a
published competing generator. Starting from $m$ Gaussian-copula scenarios, we
convert the sample to its own average-rank uniforms. Let
$\widehat p_{\mathrm{tr}}$ be the frequency, in the training sample's own
average-rank uniforms, of rows with at least
$\lceil\rho d\rceil$ coordinates below $q$. We choose
$\operatorname{round}(m\widehat p_{\mathrm{tr}})$ generated rows without
replacement. For each, an integer is drawn uniformly from
$\{\lceil\rho d\rceil,\ldots,d\}$; that many assets are selected without
replacement; their uniforms are replaced by independent
$\operatorname{Unif}(10^{-6},q)$ draws; and the row is mapped back through the
training quantiles. These events are added on top of crashes already present in
the Gaussian sample, intentionally creating severe reference-threshold
misspecification.

\section{Additional Scenario-Quality Results}
\label{app:additional-results}

\subsection{Full Rolling OOS Results}
\label{app:full-oos-results}

Tables~\ref{tab:full-ff12}--\ref{tab:full-sector} report every one of the 36
primary scenario-quality cells underlying the counts in the main text. A cell
is a panel--base--metric combination. Base and calibrated columns are means over
outer test windows; intervals are paired circular-block-bootstrap intervals for
$\Delta=\mathrm{calibrated}-\mathrm{base}$ at $\ell=5$. Negative deltas indicate
smaller error.

\begin{table}[htbp]
\centering
\scriptsize
\setlength{\tabcolsep}{2.2pt}
\caption{Complete FF12 rolling OOS results over 31 outer test windows. Base
and Cal. are across-window means; $\Delta=\mathrm{calibrated}-\mathrm{base}$.
Endpoints give the 95\% \emph{pointwise} circular block-bootstrap interval
($\ell=5$). Negative deltas indicate smaller error; bold paired-difference
blocks exclude zero.}
\label{tab:full-ff12}
\begin{tabular*}{\linewidth}{@{\extracolsep{\fill}}ll
S[table-format=1.5] S[table-format=1.5]
S[table-format=+1.5,table-model-setup=\bfseries]
S[table-format=+1.5,table-model-setup=\bfseries]
S[table-format=+1.5,table-model-setup=\bfseries]@{}}
\toprule
& & \multicolumn{2}{c}{OOS mean}
& \multicolumn{3}{c}{Paired difference} \\
\cmidrule(lr){3-4}\cmidrule(l){5-7}
Base & Metric & {Base} & {Cal.}
& {\(\Delta\)} & {2.5\%} & {97.5\%} \\
\midrule
Gaussian & Lower-tail RMSE
& 0.50617 & 0.50530 & -0.00088 & -0.00857 & +0.00816 \\
& Joint-crash gap
& 0.03692 & 0.03630
& \bfseries -0.00062 & \bfseries -0.00123 & \bfseries -0.00009 \\
& CoVaR RMSE
& 0.02261 & 0.02241 & -0.00021 & -0.00045 & +0.00004 \\
& CVaR gap
& 0.01115 & 0.01113 & -0.00002 & -0.00012 & +0.00008 \\
\addlinespace[2pt]
Student-$t$ & Lower-tail RMSE
& 0.51729 & 0.52009 & +0.00280 & -0.00561 & +0.01431 \\
& Joint-crash gap
& 0.03602 & 0.03600 & -0.00002 & -0.00056 & +0.00049 \\
& CoVaR RMSE
& 0.02319 & 0.02305 & -0.00014 & -0.00050 & +0.00015 \\
& CVaR gap
& 0.01113 & 0.01109 & -0.00004 & -0.00011 & +0.00003 \\
\addlinespace[2pt]
Stress proxy & Lower-tail RMSE
& 0.68678 & 0.62307
& \bfseries -0.06371 & \bfseries -0.11671 & \bfseries -0.02139 \\
& Joint-crash gap
& 0.05492 & 0.04531
& \bfseries -0.00961 & \bfseries -0.01720 & \bfseries -0.00329 \\
& CoVaR RMSE
& 0.02408 & 0.02332 & -0.00076 & -0.00220 & +0.00027 \\
& CVaR gap
& 0.01317 & 0.01206 & -0.00112 & -0.00250 & +0.00004 \\
\bottomrule
\end{tabular*}
\end{table}

\begin{table}[htbp]
\centering
\scriptsize
\setlength{\tabcolsep}{2.2pt}
\caption{Complete FF30 rolling OOS results over 31 outer test windows. Base
and Cal. are across-window means; $\Delta=\mathrm{calibrated}-\mathrm{base}$.
Endpoints give the 95\% \emph{pointwise} circular block-bootstrap interval
($\ell=5$). Negative deltas indicate smaller error; bold paired-difference
blocks exclude zero.}
\label{tab:full-ff30}
\begin{tabular*}{\linewidth}{@{\extracolsep{\fill}}ll
S[table-format=1.5] S[table-format=1.5]
S[table-format=+1.5,table-model-setup=\bfseries]
S[table-format=+1.5,table-model-setup=\bfseries]
S[table-format=+1.5,table-model-setup=\bfseries]@{}}
\toprule
& & \multicolumn{2}{c}{OOS mean}
& \multicolumn{3}{c}{Paired difference} \\
\cmidrule(lr){3-4}\cmidrule(l){5-7}
Base & Metric & {Base} & {Cal.}
& {\(\Delta\)} & {2.5\%} & {97.5\%} \\
\midrule
Gaussian & Lower-tail RMSE
& 0.44606 & 0.45265 & +0.00659 & -0.00744 & +0.01883 \\
& Joint-crash gap
& 0.02682 & 0.02643 & -0.00039 & -0.00145 & +0.00048 \\
& CoVaR RMSE
& 0.02519 & 0.02614 & +0.00095 & -0.00042 & +0.00293 \\
& CVaR gap
& 0.01226 & 0.01215 & -0.00011 & -0.00039 & +0.00018 \\
\addlinespace[2pt]
Student-$t$ & Lower-tail RMSE
& 0.46562 & 0.46821 & +0.00259 & -0.00561 & +0.01282 \\
& Joint-crash gap
& 0.02932 & 0.02927 & -0.00005 & -0.00099 & +0.00098 \\
& CoVaR RMSE
& 0.02469 & 0.02708
& \bfseries +0.00239 & \bfseries +0.00017 & \bfseries +0.00541 \\
& CVaR gap
& 0.01214 & 0.01260 & +0.00046 & -0.00011 & +0.00116 \\
\addlinespace[2pt]
Stress proxy & Lower-tail RMSE
& 0.59949 & 0.52642
& \bfseries -0.07308 & \bfseries -0.14331 & \bfseries -0.01794 \\
& Joint-crash gap
& 0.04133 & 0.03407
& \bfseries -0.00727 & \bfseries -0.01466 & \bfseries -0.00113 \\
& CoVaR RMSE
& 0.02636 & 0.02829
& \bfseries +0.00193 & \bfseries +0.00074 & \bfseries +0.00322 \\
& CVaR gap
& 0.01410 & 0.01378 & -0.00032 & -0.00087 & +0.00022 \\
\bottomrule
\end{tabular*}
\end{table}

\begin{table}[htbp]
\centering
\scriptsize
\setlength{\tabcolsep}{2.2pt}
\caption{Complete SectorETF rolling OOS results over 22 outer test windows.
Base and Cal. are across-window means;
$\Delta=\mathrm{calibrated}-\mathrm{base}$. Endpoints give the 95\%
\emph{pointwise} circular block-bootstrap interval ($\ell=5$). Negative
deltas indicate smaller error; bold paired-difference blocks exclude zero.}
\label{tab:full-sector}
\begin{tabular*}{\linewidth}{@{\extracolsep{\fill}}ll
S[table-format=1.5] S[table-format=1.5]
S[table-format=+1.5,table-model-setup=\bfseries]
S[table-format=+1.5,table-model-setup=\bfseries]
S[table-format=+1.5,table-model-setup=\bfseries]@{}}
\toprule
& & \multicolumn{2}{c}{OOS mean}
& \multicolumn{3}{c}{Paired difference} \\
\cmidrule(lr){3-4}\cmidrule(l){5-7}
Base & Metric & {Base} & {Cal.}
& {\(\Delta\)} & {2.5\%} & {97.5\%} \\
\midrule
Gaussian & Lower-tail RMSE
& 0.58032 & 0.59007 & +0.00975 & -0.00044 & +0.02708 \\
& Joint-crash gap
& 0.03979 & 0.04038 & +0.00060 & +0.00000 & +0.00137 \\
& CoVaR RMSE
& 0.02623 & 0.02641 & +0.00018 & +0.00000 & +0.00042 \\
& CVaR gap
& 0.01341 & 0.01337 & -0.00004 & -0.00017 & +0.00009 \\
\addlinespace[2pt]
Student-$t$ & Lower-tail RMSE
& 0.58322 & 0.58312 & -0.00010 & -0.00030 & +0.00000 \\
& Joint-crash gap
& 0.04038 & 0.04038 & 0.00000 & 0.00000 & 0.00000 \\
& CoVaR RMSE
& 0.02661 & 0.02654 & -0.00007 & -0.00020 & +0.00000 \\
& CVaR gap
& 0.01303 & 0.01302 & -0.00001 & -0.00003 & +0.00000 \\
\addlinespace[2pt]
Stress proxy & Lower-tail RMSE
& 0.76322 & 0.68708
& \bfseries -0.07614 & \bfseries -0.11288 & \bfseries -0.03992 \\
& Joint-crash gap
& 0.05774 & 0.04771
& \bfseries -0.01003 & \bfseries -0.01597 & \bfseries -0.00427 \\
& CoVaR RMSE
& 0.02873 & 0.02672
& \bfseries -0.00201 & \bfseries -0.00388 & \bfseries -0.00065 \\
& CVaR gap
& 0.01597 & 0.01416
& \bfseries -0.00181 & \bfseries -0.00286 & \bfseries -0.00075 \\
\bottomrule
\end{tabular*}
\end{table}

\clearpage
\subsection{Signed Joint-Crash Frequency}
\label{app:signed-crash}

For the stress proxy, the signed calibrated-minus-base change in generated
joint-crash frequency is negative in FF12, FF30, and SectorETF: $-0.01009$,
$-0.00706$, and $-0.01136$, with respective $\ell=5$ pointwise intervals
$[-0.01714,\,-0.00417]$, $[-0.01452,\,-0.00132]$, and
$[-0.01630,\,-0.00606]$. These use the primary $q=0.05$, $\rho=0.5$, and
circular block-bootstrap protocol.

\subsection{Selected-Strength Frequencies}

Table~\ref{tab:strength-frequency} reports the selected-strength counts over
outer windows. Classical generators select zero in
58.1--95.5\% of windows, whereas the stress proxy selects zero in
35.5--38.7\%. The proxy nevertheless does not always select the most aggressive
map: $\alpha=1$ is selected in 29.0\%, 22.6\%, and 45.5\% of FF12, FF30, and
SectorETF windows.

\begin{table}[htbp]
\centering
\footnotesize
\setlength{\tabcolsep}{2.2pt}
\caption{Selected-strength counts under the raw-unit selector. Counts are outer
windows; FF12 and FF30 have 31 windows each, and SectorETF has 22.}
\label{tab:strength-frequency}
\begin{tabular*}{\linewidth}{@{\extracolsep{\fill}}ll
S[table-format=2.0] S[table-format=2.0] S[table-format=2.0]
S[table-format=2.0] S[table-format=2.0]@{}}
\toprule
& & \multicolumn{5}{c}{Selected strength \(\widehat\alpha\)} \\
\cmidrule(l){3-7}
Panel & Base
& {\(0\)} & {\(0.25\)} & {\(0.50\)} & {\(0.75\)} & {\(1.00\)} \\
\midrule
FF12 & Gaussian & 21 & 5 & 1 & 2 & 2 \\
& Student-$t$ & 25 & 2 & 1 & 1 & 2 \\
& Stress proxy & 12 & 2 & 6 & 2 & 9 \\
\addlinespace[2pt]
FF30 & Gaussian & 18 & 3 & 1 & 3 & 6 \\
& Student-$t$ & 18 & 4 & 3 & 2 & 4 \\
& Stress proxy & 11 & 5 & 5 & 3 & 7 \\
\addlinespace[2pt]
SectorETF & Gaussian & 18 & 0 & 2 & 0 & 2 \\
& Student-$t$ & 21 & 1 & 0 & 0 & 0 \\
& Stress proxy & 8 & 2 & 1 & 1 & 10 \\
\bottomrule
\end{tabular*}
\end{table}

\subsection{Self-Ranked and Marginal-Shift Diagnostics}

Table~\ref{tab:self-ranked} reports the proxy under separate within-sample
ranks. Only FF12 joint-crash gap improves; SectorETF lower-tail RMSE worsens.
The primary reference-threshold gains therefore should not be described as
broad pure-copula improvements.

\begin{table}[htbp]
\centering
\footnotesize
\setlength{\tabcolsep}{2.2pt}
\caption{Self-ranked stress-proxy audit over 31 FF12, 31 FF30, and 22
SectorETF outer test windows. Columns report the across-window mean paired
difference $\Delta=\mathrm{calibrated}-\mathrm{base}$ and the 2.5\%/97.5\%
endpoints of its \emph{pointwise} circular block-bootstrap interval
($\ell=5$). Negative is better; bold metric blocks exclude zero.}
\label{tab:self-ranked}
\begin{tabular*}{\linewidth}{@{\extracolsep{\fill}}l
S[table-format=+1.5,table-model-setup=\bfseries]
S[table-format=+1.5,table-model-setup=\bfseries]
S[table-format=+1.5,table-model-setup=\bfseries]
S[table-format=+1.5,table-model-setup=\bfseries]
S[table-format=+1.5,table-model-setup=\bfseries]
S[table-format=+1.5,table-model-setup=\bfseries]@{}}
\toprule
& \multicolumn{3}{c}{Lower-tail RMSE}
& \multicolumn{3}{c}{Joint-crash gap} \\
\cmidrule(lr){2-4}\cmidrule(l){5-7}
Panel
& {\(\Delta\)} & {2.5\%} & {97.5\%}
& {\(\Delta\)} & {2.5\%} & {97.5\%} \\
\midrule
FF12
& +0.00576 & -0.01173 & +0.02427
& \bfseries -0.00109 & \bfseries -0.00193 & \bfseries -0.00030 \\
FF30
& +0.00527 & -0.00137 & +0.01311
& +0.00014 & -0.00039 & +0.00067 \\
SectorETF
& \bfseries +0.01962 & \bfseries +0.00015 & \bfseries +0.03950
& +0.00039 & -0.00070 & +0.00163 \\
\bottomrule
\end{tabular*}
\end{table}

Calibration also changes the proxy's raw-return marginals: mean
base-versus-calibrated KS distance is $0.0197$--$0.0215$, and mean
one-dimensional Wasserstein distance is 5.20--6.13 basis points of daily
return. These diagnostics establish a nonzero marginal channel and are
consistent with, but do not themselves identify, why the two audits differ.

\subsection{Selector-Scale Sensitivity}

Normalizing each validation-score component by its base error changes 79 of 252
base-by-window decisions (31.3\%). Nevertheless, all six proxy
lower-tail/joint-crash cells retain intervals below zero across
$\ell\in\{1,3,5,8\}$; four pass the exploratory $\ell=5$ BH check. Relative proxy
reductions become 8.7\%, 8.8\%, and 7.1\% for lower-tail RMSE and 16.2\%,
12.4\%, and 12.4\% for joint-crash gap on FF12, FF30, and SectorETF. At $\ell=5$,
normalization yields 11 improvements and no worsenings (BH: seven and zero), so
the raw proxy CoVaR cost is selector-scale-sensitive. The main proxy direction
is stable across the tested selector scalings and block lengths, although the
selected strengths are not scale invariant.

\subsection{Block-Length Sensitivity}
\label{app:block-sensitivity}

Across the 36 primary cells, pointwise improvement counts are 10, 10, 9, and 9
for $\ell=1,3,5,8$; worsening counts are 3, 3, 2, and 1. All six proxy
lower-tail/joint-crash improvements retain intervals below zero at every tested
block length. The exploratory BH-10\% check on the $\ell=5$ null-centered
bootstrap $p$-values flags seven improvements and one worsening. The bootstrap
captures variation across rolling windows but not repeated scenario or flow
seeds.

\subsection{Descriptive External COMET Flows Diagnostic}

For descriptive regime stratification, let $V_t$ be VIX
\citep{cboevixhistorical} aligned to return dates and $D_t$ the
drawdown of the market proxy formed from the cross-sectional mean return. With
$\kappa_\gamma$ denoting the empirical $\gamma$-quantile of VIX over the full aligned sample,
\[
G_t=\begin{cases}
\text{crisis}, & V_t\ge \kappa_{0.85}\ \text{or}\ D_t\le -0.20,\\
\text{calm}, & V_t<\kappa_{0.50}\ \text{and}\ D_t>-0.20,\\
\text{stress}, & \text{otherwise}.
\end{cases}
\]
A drawdown breach overrides a low-VIX calm label. These full-sample labels are
used for the same-slice external diagnostic and for post-hoc stress/crisis
portfolio summaries, but never enter the primary rolling experiment or
portfolio allocation. All portfolio claims and tables reported here use all
periods (\texttt{sample=all}). Here, ``stress'' is a market-state label,
distinct from the constructed stress-proxy generator.

The frozen diagnostic uses FF12 daily data through April 30, 2026. Within each
regime, we instantiate the authors' \texttt{COMETFlow} model class under our
local training wrapper as COMET-05, with hidden dimensions $(32,32)$, up to 40
epochs, early-stopping patience 13 with restoration of the best validation
state, batch size 512, a final 10\% chronological model-validation suffix, and 1,000
generated scenarios. We use one deterministic realization per regime, with
seed base 123 and deterministic regime-index offsets; no repeated-seed interval
is available. Lower-tail RMSE is unchanged in calm, falls from $0.126$ to
$0.082$ (34.8\%) in stress, and falls from $0.402$ to $0.095$ (76.4\%) in crisis.
The crisis correlation RMSE falls from $0.332$ to $0.038$, indicating severe
base mismatch in this run. Because COMET is fit within each regime slice and
scenario quality is evaluated against that same complete slice, this result is
descriptive rather than external OOS evidence.

\section{Mean--CVaR Decision Study}
\label{app:portfolio-study}

\subsection{Portfolio Objective and Optimization Protocol}

For FF12, let
\[
\mathcal W=\{w\in\mathbb R^d:\boldsymbol 1_d^\top w=1,\
0\le w_k\le 0.25,\ k=1,\ldots,d\}.
\]
For a scenario sample $Y=(y_s)_{s=1}^{N_{\mathrm{scen}}}$, define
$R_{w,s}=y_s^\top w$, $R_w=(R_{w,s})_{s=1}^{N_{\mathrm{scen}}}$, and
$\widehat\mu_Y(w)=N_{\mathrm{scen}}^{-1}\sum_{s=1}^{N_{\mathrm{scen}}}R_{w,s}$. For
$N_{\mathrm{cand}}\in\mathbb N_+$, the optimizer draws a finite candidate set
$\mathcal W_{\mathrm{cand}}=\{w^{(h)}\}_{h=1}^{N_{\mathrm{cand}}}\subset\mathcal W$
from a Dirichlet distribution and selects
\[
\widehat w\in\operatorname*{arg\,max}_{w\in\mathcal W_{\mathrm{cand}}}
\left\{\widehat\mu_Y(w)
-5\,\widehat{\operatorname{CVaR}}^{\mathrm{loss}}_{0.95}
\bigl(-R_w\bigr)\right\},
\]
where, for a finite loss vector $\zeta=(\zeta_h)_{h=1}^{N_{\mathrm{scen}}}$,
\[
\widehat Q_{0.95}(\zeta)=\operatorname{Quantile}_{0.95}(\zeta),\qquad
\widehat{\operatorname{CVaR}}^{\mathrm{loss}}_{0.95}(\zeta)=
\frac{\sum_h \zeta_h\mathbb I\{\zeta_h\ge\widehat Q_{0.95}(\zeta)\}}
{\sum_h\mathbb I\{\zeta_h\ge\widehat Q_{0.95}(\zeta)\}},
\]
and $\widehat Q_{0.95}$ uses linear interpolation. The monthly study uses 120
training months, 400 scenarios, and 200 feasible candidates. The daily
sensitivity uses 1,260 training days, 250 scenarios, 100 candidates, and a
21-day holding period. Let $w_{-1}=0$,
$\mathrm{TO}_t=\|w_t-w_{t-1}\|_1$, and let $x_t$ be the realized simple-return
vector. At each rebalance, including initial formation, net return is
$r_t^{\mathrm{net}}=x_t^\top w_t-10^{-3}\mathrm{TO}_t$; between daily
rebalances, turnover and cost are zero. Neither protocol uses regime
labels as allocation inputs. Only for the constructed stress proxy, a separate
portfolio gate splits the current portfolio training sample as
$X^{\mathrm{port}}=(X^{\mathrm{gate,fit}},X^{\mathrm{gate,val}})$, with a 25\%
chronological suffix. On $X^{\mathrm{gate,fit}}$, it generates base scenarios,
runs TailCalib (including TailCalib's own internal selector), and obtains
temporary base and calibrated weights using separate random candidate draws.
Their gross loss CVaRs are compared on $X^{\mathrm{gate,val}}$. If the
calibrated value is larger, the final allocation on all $X^{\mathrm{port}}$
falls back to the base; otherwise full-window generation, calibration, and
optimization are recomputed. Thus this auxiliary screen is not a paired
candidate-set comparison and is distinct from $X^{\mathrm{val}}$ in the
scenario-calibration selector.

For the tables below, ``realized CVaR'' applies the same empirical-quantile
definition above to realized losses; smaller is favorable. Annualized return,
Sharpe ratio, and maximum drawdown are favorable when larger, while realized
CVaR, turnover, and transaction cost are favorable when smaller. Deltas are
calibrated minus base. For a net-return series of length $N_{\mathrm{OOS}}$
with periods per year $\nu_{\mathrm{yr}}$, let
$\bar r=N_{\mathrm{OOS}}^{-1}\sum_{t=1}^{N_{\mathrm{OOS}}}r_t^{\mathrm{net}}$
and let $\widehat\sigma_r$ be its sample standard deviation. Annualized return is
$(1+\bar r)^{\nu_{\mathrm{yr}}}-1$, annualized volatility is
$\widehat\sigma_r\sqrt{\nu_{\mathrm{yr}}}$, and Sharpe is their ratio. Wealth and drawdown use
the cumulative product of $1+r_t^{\mathrm{net}}$; reported turnover is the
sample mean of $\mathrm{TO}_t$, and ``Cost'' is the total OOS transaction cost.

\subsection{Monthly Results}

Table~\ref{tab:portfolio-monthly} lists all 18 full-sample monthly comparisons.
Intervals use a paired circular block bootstrap with
$(\ell,B_{\mathrm{boot}})=(6,5000)$. Every
interval spans zero.

\begin{table}[H]
\centering
\scriptsize
\setlength{\tabcolsep}{1.8pt}
\caption{Complete unconditional monthly FF12 mean--CVaR results
($N_{\mathrm{OOS}}=316$ realized months). Columns report base and calibrated
means, followed by calibrated-minus-base deltas and the 2.5\%/97.5\% endpoints
of their circular block-bootstrap intervals
$(\ell,B_{\mathrm{boot}})=(6,5000)$. Larger is favorable for return, Sharpe,
and maximum drawdown; smaller is favorable for realized CVaR, turnover, and
cost. All intervals span zero. ``Cost'' is total OOS transaction cost.}
\label{tab:portfolio-monthly}
\begin{tabular*}{\linewidth}{@{\extracolsep{\fill}}ll
S[table-format=+1.6] S[table-format=+1.6]
S[table-format=+1.6] S[table-format=+1.6] S[table-format=+1.6]@{}}
\toprule
& & \multicolumn{2}{c}{Mean}
& \multicolumn{3}{c}{Paired difference} \\
\cmidrule(lr){3-4}\cmidrule(l){5-7}
Base & Metric & {Base} & {Cal.}
& {\(\Delta\)} & {2.5\%} & {97.5\%} \\
\midrule
Gaussian & Ann. return
& 0.093878 & 0.092326 & -0.001552 & -0.006603 & +0.002930 \\
& Sharpe
& 0.706960 & 0.699799 & -0.007161 & -0.043853 & +0.025874 \\
& Max drawdown
& -0.419211 & -0.429503 & -0.010292 & -0.015957 & +0.014452 \\
& Realized CVaR
& 0.085213 & 0.084737 & -0.000475 & -0.001842 & +0.001190 \\
& Mean turnover
& 0.659761 & 0.661631 & +0.001871 & -0.011823 & +0.014599 \\
& Cost
& 0.208484 & 0.209075 & +0.000591 & -0.003736 & +0.004613 \\
\addlinespace[2pt]
Student-$t$ & Ann. return
& 0.089158 & 0.085140 & -0.004018 & -0.008989 & +0.000556 \\
& Sharpe
& 0.666400 & 0.641798 & -0.024602 & -0.063718 & +0.010733 \\
& Max drawdown
& -0.447791 & -0.454267 & -0.006476 & -0.021736 & +0.023217 \\
& Realized CVaR
& 0.087489 & 0.086577 & -0.000912 & -0.003365 & +0.001736 \\
& Mean turnover
& 0.648776 & 0.652382 & +0.003606 & -0.011742 & +0.018904 \\
& Cost
& 0.205013 & 0.206153 & +0.001139 & -0.003710 & +0.005974 \\
\addlinespace[2pt]
Stress proxy & Ann. return
& 0.089069 & 0.088728 & -0.000341 & -0.004510 & +0.003467 \\
& Sharpe
& 0.682751 & 0.680321 & -0.002430 & -0.036456 & +0.028329 \\
& Max drawdown
& -0.442447 & -0.431189 & +0.011258 & -0.016985 & +0.017846 \\
& Realized CVaR
& 0.084340 & 0.084817 & +0.000478 & -0.002681 & +0.002807 \\
& Mean turnover
& 0.656341 & 0.659941 & +0.003600 & -0.010096 & +0.017194 \\
& Cost
& 0.207404 & 0.208541 & +0.001138 & -0.003190 & +0.005433 \\
\bottomrule
\end{tabular*}
\end{table}

\subsection{Daily Sensitivity}

Table~\ref{tab:portfolio-daily} lists all 18 full-sample daily comparisons.
Intervals use $(\ell,B_{\mathrm{boot}})=(21,2000)$. Three Gaussian intervals are favorable:
realized CVaR, turnover, and transaction cost. The cost result is not an
independent outcome: under the fixed 10-bp rate it mechanically rescales the
accumulated turnover change. All return, Sharpe, and drawdown intervals span
zero, as do all Student-$t$ and stress-proxy intervals.

\begin{table}[H]
\centering
\footnotesize
\setlength{\tabcolsep}{1.8pt}
\caption{Complete unconditional daily FF12 sensitivity
($N_{\mathrm{OOS}}=7{,}889$ realized days). Columns report base and calibrated
means, followed by calibrated-minus-base deltas and the 2.5\%/97.5\% endpoints
of their circular block-bootstrap intervals
$(\ell,B_{\mathrm{boot}})=(21,2000)$. Larger is favorable for return, Sharpe,
and maximum drawdown; smaller is favorable for realized CVaR, turnover, and
cost. Bold paired-difference blocks have intervals excluding zero. ``Cost'' is
total OOS transaction cost.}
\label{tab:portfolio-daily}
\begin{tabular*}{\linewidth}{@{\extracolsep{\fill}}ll
S[table-format=+1.6] S[table-format=+1.6]
S[table-format=+1.6,table-model-setup=\bfseries]
S[table-format=+1.6,table-model-setup=\bfseries]
S[table-format=+1.6,table-model-setup=\bfseries]@{}}
\toprule
& & \multicolumn{2}{c}{Mean}
& \multicolumn{3}{c}{Paired difference} \\
\cmidrule(lr){3-4}\cmidrule(l){5-7}
Base & Metric & {Base} & {Cal.}
& {\(\Delta\)} & {2.5\%} & {97.5\%} \\
\midrule
Gaussian & Ann. return
& 0.113644 & 0.113543 & -0.000101 & -0.007279 & +0.007133 \\
& Sharpe
& 0.698176 & 0.701546 & +0.003370 & -0.040104 & +0.049685 \\
& Max drawdown
& -0.475105 & -0.485999 & -0.010894 & -0.025338 & +0.033778 \\
& Realized CVaR
& 0.024547 & 0.024333
& \bfseries -0.000213 & \bfseries -0.000359 & \bfseries -0.000078 \\
& Mean turnover
& 0.035316 & 0.034251
& \bfseries -0.001065 & \bfseries -0.001834 & \bfseries -0.000326 \\
& Cost
& 0.278607 & 0.270205
& \bfseries -0.008401 & \bfseries -0.014468 & \bfseries -0.002570 \\
\addlinespace[2pt]
Student-$t$ & Ann. return
& 0.110571 & 0.111278 & +0.000707 & -0.005111 & +0.006193 \\
& Sharpe
& 0.685029 & 0.690453 & +0.005424 & -0.030441 & +0.040149 \\
& Max drawdown
& -0.483816 & -0.483253 & +0.000564 & -0.019852 & +0.025958 \\
& Realized CVaR
& 0.024267 & 0.024305 & +0.000038 & -0.000078 & +0.000159 \\
& Mean turnover
& 0.033290 & 0.032786 & -0.000505 & -0.001087 & +0.000083 \\
& Cost
& 0.262629 & 0.258648 & -0.003980 & -0.008573 & +0.000654 \\
\addlinespace[2pt]
Stress proxy & Ann. return
& 0.112573 & 0.114305 & +0.001732 & -0.004413 & +0.007728 \\
& Sharpe
& 0.689680 & 0.702958 & +0.013278 & -0.024340 & +0.051798 \\
& Max drawdown
& -0.474987 & -0.466861 & +0.008127 & -0.019391 & +0.029192 \\
& Realized CVaR
& 0.024501 & 0.024488 & -0.000013 & -0.000137 & +0.000112 \\
& Mean turnover
& 0.034185 & 0.033573 & -0.000613 & -0.001351 & +0.000113 \\
& Cost
& 0.269687 & 0.264855 & -0.004832 & -0.010661 & +0.000895 \\
\bottomrule
\end{tabular*}
\end{table}

\clearpage
\section{Reproducibility Details}

Rolling data come from the Kenneth French Data Library (FF12/FF30)
\citep{frenchdatalibrary} and a Stooq-first, Yahoo-fallback loader
\citep{stooqhistorical,yahoofinancehistorical} for the original nine Sector
SPDR ETFs; the
legacy ETF cache does not record which backend supplied each series. The
scenario-quality, self-ranked, and portfolio runs use Python 3.11.5 with NumPy
1.26.4, pandas 2.1.4, and SciPy 1.11.4
\citep{harris2020numpy,mckinney2010pandas,virtanen2020scipy}. The COMET diagnostic uses a separate
Python 3.11.5 environment with NumPy 2.4.6, pandas 3.0.3, SciPy 1.17.1, and
PyTorch 2.12.0 \citep{paszke2019pytorch}. For the primary rolling scenario-quality experiment, scenario
and flow random seeds are deterministic by outer window: the configured seed
bases are 41 for FF12, 79 for FF30, and 113 for SectorETF, with the
rolling-window index added. Its pointwise circular-bootstrap seed is 123; this
value is not a scenario-generator seed in the primary rolling experiment. The
null-centered and self-ranked procedures use separately recorded deterministic
seeds, while the COMET diagnostic separately uses seed base 123 as stated
above. Scenario-quality intervals use 5,000 bootstrap replications; monthly and
daily decision intervals use 5,000 and 2,000, respectively. Each primary
scenario-quality window has one scenario/flow seed, so the reported intervals
quantify across-window sampling variation rather than algorithmic-seed
variation. The v2 auxiliary protocol is commit
\texttt{0778210}; the primary scenario chain is copied byte-for-byte from the
verified v1 bundle. The COMET wrapper pins the clean author-code checkout to
commit \texttt{418da4b}, forces central processing unit (CPU) execution with one
PyTorch intra-op thread
and deterministic algorithms, and produced byte-identical copies of the four
recorded comma-separated value (CSV) outputs in a duplicate rerun. The release tag
\texttt{mlxor-2026-paper-v2} and v2 manifest record the complete producer and
upstream commits.

The complete frozen bundle is maintained in the companion experiment repository
\url{https://github.com/Stellasxm/tail-dependence-calibration} under tag
\texttt{mlxor-2026-paper-v2}; all artifact paths below are relative to that
repository and tag.
The complete 36-cell tables use
\path{artifacts/mlxor2026/v2/tables/oos_main_table.csv}; strength frequencies
use \path{artifacts/mlxor2026/v2/selector/selector_strength_by_window.csv}.
Block-length and raw-selector BH results use
\path{artifacts/mlxor2026/v2/inference/block_bootstrap_sensitivity.csv}, while
normalized-selector sensitivity uses
\path{artifacts/mlxor2026/v2/inference/normalized_primary_block_inference.csv}.
The self-ranked audit uses
\path{artifacts/mlxor2026/v2/self_ranked/self_ranked_robustness_summary.csv}.
The portfolio tables use the \texttt{sample=all} rows in
\path{artifacts/mlxor2026/v2/portfolio/monthly/walk_forward_portfolio_ci.csv}
and \path{artifacts/mlxor2026/v2/portfolio/daily/walk_forward_portfolio_ci.csv}.
The external diagnostic uses
\path{artifacts/mlxor2026/v2/external/cometflows/scenario_quality_by_regime.csv}.
File hashes, exact producer commits, configurations, and environments are
recorded in \path{artifacts/mlxor2026/v2/run_manifest.json}.

\end{document}